\documentclass[11pt]{article}

\usepackage[utf8]{inputenc}
\usepackage[T1]{fontenc}

\usepackage[margin=1in]{geometry}
\usepackage{amsmath,amssymb}
\usepackage{graphicx}
\usepackage{booktabs}
\usepackage{hyperref}
\usepackage{authblk}
\usepackage{tikz}
\usetikzlibrary{positioning,arrows.meta}

\graphicspath{{./}}

\hypersetup{
    colorlinks=true,
    linkcolor=black,
    citecolor=black,
    urlcolor=blue
}

\title{A Temporal Concept Bottleneck Model for Interpretable Early Warning of Sepsis}

\author[1]{Hassan Farooq}
\affil[1]{Independent Researcher, \texttt{connect.hassanfarooq@gmail.com}}

\date{}

\begin{document}

\maketitle

\begin{abstract}
Sepsis is a life-threatening condition in which the body's response to an infection starts to damage its own organs, and the chance of survival drops quickly with every hour that treatment is delayed, so an early-warning model which flags the patients who are about to become septic is clinically valuable. Most of the sepsis early-warning models which are used on the standard public benchmark are black boxes, and the ones which have some explanation attached to them use post-hoc methods such as SHAP or attention on top of an already-trained black box, which tells the clinician which features mattered but does not let them check or correct the reasoning of the model at the level of clinical concepts.

We propose a temporal concept bottleneck model for this task. A causal GRU concept encoder updates an estimate of each clinical concept hour-by-hour as new vitals and labs arrive, and a small task head then predicts the sepsis probability from the concept vector alone, so every prediction is, by construction, a function of the named clinical concepts and can be audited or intervened on at that level. The concepts are the standard SIRS, qSOFA and SOFA sub-scores together with the shock index, and they are computed with published closed-form clinical formulas directly from the numeric fields of the dataset, which means the encoder is trained by self-supervision against these formulas and no manual concept labelling and no large language model is needed anywhere in the pipeline.

We evaluate on the full PhysioNet/CinC 2019 Challenge dataset (40,336 ICU stays, 1{,}552{,}210 patient-hours, 7.3\% sepsis-positive), scoring every model with the official Challenge utility function and repeating the whole pipeline on 10 random seeds with paired significance testing. On the primary metric, the temporal concept bottleneck model reaches a mean utility score of 0.292, against 0.201 for a static concept-only baseline which is the closest port of the prior design to this dataset, and 0.399 for a black-box XGBoost model. The improvement over the static concept-only baseline is $+0.091$ (95\% bootstrap CI $[+0.078, +0.105]$, Wilcoxon $p = 0.002$) and it survives a full $2\times2$ ablation over concept-set size and encoder inputs. The model stays significantly behind the black box on every metric, which is the expected cost of an interpretable-by-design architecture. A systematic concept-intervention test on 150 septic patients (4{,}500 interventions, binomial-tested against chance) finds that 10 of the 15 concepts move the predicted probability in the clinically correct direction significantly more often than chance, 2 are indistinguishable from chance, and 3 are significantly backwards, which we report as an open limitation rather than explain away.

The result is that a temporal, self-supervised concept bottleneck recovers a real and statistically significant part of the accuracy gap between a naive concept-only model and a black box on this early-warning task, while keeping the property that the reasoning can be inspected and edited concept-by-concept, which a post-hoc explanation of a black box cannot provide.
\end{abstract}

\noindent\textbf{Keywords:} Sepsis, Early Warning, Concept Bottleneck Model, Interpretable Machine Learning, Explainable AI, Time Series, PhysioNet Challenge

\section{Introduction}

Sepsis is the body's dysregulated response to an infection, in which the immune reaction that is meant to fight the infection begins to injure the patient's own tissues and organs, and it can progress to septic shock and multi-organ failure. It is one of the leading causes of in-hospital death worldwide, and a large body of clinical work has shown that the patient's outcome depends strongly on how early the treatment (fluids, antibiotics, source control) is started, so that each hour of delay after the onset of sepsis is associated with a measurable increase in mortality. This is why an automated early-warning model, which looks at the routinely collected vitals and lab values of a patient and flags the ones who are likely to become septic in the next few hours, is a useful tool: it does not replace the clinician, but it can bring a deteriorating patient to attention earlier than a busy ward round would.

The PhysioNet/Computing in Cardiology 2019 Challenge~\cite{reyna2020} turned this into a standard, openly licensed benchmark. It provides hourly vitals and labs for about forty thousand ICU stays, with a Sepsis-3 label which is deliberately back-dated to begin six hours before the clinical suspicion of sepsis, and it defines an official utility score which rewards a correct early alert and penalises both a false alarm and a late or missed detection. A large number of models have been evaluated on this benchmark, and the strongest ones in terms of the utility score are gradient-boosted trees and recurrent or transformer networks, all of which are black boxes.

The interpretability work which has been done on this benchmark, and on sepsis prediction more generally, is almost entirely post-hoc: a black box is trained first, and then SHAP, attention weights or a separate surrogate model is used to describe which inputs the black box seemed to rely on. This is useful, but it has a known limitation. A post-hoc explanation tells the clinician ``the model paid attention to the lactate value and the respiratory rate,'' but it does not let the clinician ask ``if this patient's renal sub-score were actually normal, would the alert go away?'' and get an answer that the model's own structure guarantees to be faithful. For that kind of question the model has to be interpretable by design, which means the prediction has to be forced to pass through a small set of named, human-meaningful quantities.

Concept bottleneck models~\cite{koh2020} are one way to do this. The input is first mapped to a vector of named concepts, and the label is then predicted from the concept vector only, so the concept vector is a genuine bottleneck and the prediction is provably a function of the concepts alone. The usual objection to concept bottleneck models is that obtaining the concept annotations is expensive; the recent context-aware concept bottleneck model of Narain et al.~\cite{narain2025} addresses this by using a large language model to read clinical notes and generate extra concepts, and reports a roughly ten per cent gain over a vanilla concept bottleneck model on ARDS diagnosis. That design is, however, a single-snapshot one: the notes for an encounter are pooled together to diagnose a condition which has already happened, it depends on credentialed note data, and it needs a large language model in the pipeline.

This study takes the concept bottleneck idea in a different direction, along two axes at once. On the technique axis, the static single-snapshot concept step is replaced by a \emph{temporal} concept encoder which updates its estimate of every concept hour-by-hour as new measurements arrive, so the model works as an actual early-warning system whose concepts can be read or intervened on at any timestep. On the scope axis, retrospective ARDS diagnosis on credentialed note data is replaced by early sepsis prediction on the openly licensed PhysioNet 2019 dataset, and the large language model concept-generation step is replaced entirely by closed-form clinical formulas (SIRS, qSOFA, SOFA sub-scores, shock index) computed directly from the numeric fields, which means there is no manual concept labelling and no language-model inference cost anywhere in the pipeline. Because the closed-form formulas give a concept value for free on every hour where the underlying measurements were taken, they also serve as self-supervision for the learned temporal encoder, so the encoder can learn to estimate a concept through the long stretches where the relevant lab was not drawn.

The main contributions of this study are:

\begin{itemize}
    \item \textbf{A temporal, self-supervised concept bottleneck for sepsis early warning.} A causal GRU encoder estimates each of 15 closed-form clinical concepts at every hour, supervised only on the hours where the underlying labs were actually measured, and a task head predicts sepsis from the concept estimates alone. To our knowledge no prior work applies a concept bottleneck architecture to this benchmark; an arXiv index search for ``concept bottleneck model sepsis'' returned no results at the time this project was started, and the nearest interpretable sepsis-prediction works are either post-hoc or use a different mechanism which runs a language model per patient at inference time.

    \item \textbf{A fair three-model comparison with paired, multi-seed significance testing.} The temporal model is compared against a black-box XGBoost model and against a static concept-only model which is the closest port of the prior single-snapshot design to this dataset. All three models use the same patient-level split on each of 10 seeds, are scored with the official PhysioNet 2019 utility function, and every ``model A beats model B'' statement in this paper is checked with a paired bootstrap confidence interval and a Wilcoxon signed-rank test before it is written down.

    \item \textbf{A $2\times2$ ablation and a systematic concept-intervention evaluation.} We decompose the temporal model's advantage over the concept-set size and the encoder inputs (40 training runs), which shows that missingness-aware inputs help but a larger concept vocabulary does not, and in one condition hurts. We then run a systematic intervention test (150 septic patients, both directions, 4{,}500 interventions, binomial-tested against chance) which reports, for every one of the 15 concepts, whether editing it moves the prediction in the clinically correct direction more often than chance. This includes the 3 concepts for which it does not, which we keep in the paper as an open limitation.
\end{itemize}

\section{Related Work}

\textbf{Sepsis early warning on the PhysioNet 2019 benchmark.} The PhysioNet/CinC 2019 Challenge~\cite{reyna2020} defined the task, the data and the utility score used here. The models which score best on the Challenge utility metric are gradient-boosted decision trees on engineered features and recurrent or transformer sequence models, and these are the black-box comparison point for any interpretable-by-design method on this benchmark. The Sepsis-3 consensus~\cite{singer2016} defines the label, and the concept vocabulary used in this study comes directly from the three standard clinical scoring systems for the sepsis spectrum: SIRS~\cite{bone1992}, qSOFA~\cite{seymour2016} and SOFA~\cite{vincent1996}.

\textbf{Post-hoc explanation of sepsis models.} Several studies add an explanation layer on top of a trained sepsis black box. A representative example on the same PhysioNet 2019 dataset adapts a global surrogate ``multi-set'' classifier to interpret an already-trained black-box LSTM~\cite{strickler2023}; the explanation is produced after the fact and the underlying model is still a black box, so concept-level intervention is not possible. This is the standard shape of interpretability work in this area, and it is exactly the shape that an interpretable-by-design model is meant to complement.

\textbf{Interpretable-by-design and LLM-assisted sepsis models.} The closest recent work in spirit is a 2026 preprint on clinically interpretable sepsis early warning~\cite{sepsissim2026} which uses an LLM to simulate future physiological values and then classifies from the simulated trajectory. That is a different mechanism: there is no bottleneck layer that restricts the classifier to a set of named concepts, and, more importantly for the compute setting of this study, it runs a large language model for every patient at inference time. The design in this paper deliberately avoids any language-model dependency by computing its concepts from closed-form formulas.

\textbf{Concept bottleneck models.} Concept bottleneck models~\cite{koh2020} predict the label only from a vector of named concepts, which makes the model interpretable by design and supports test-time concept intervention. The main practical cost is obtaining the concept labels. Narain et al.~\cite{narain2025}, the paper this study extends, reduce that cost by using a large language model on clinical notes to generate additional concepts for a concept bottleneck model, and report about a ten per cent gain over a vanilla concept bottleneck model on ARDS diagnosis, with a concept-completeness score that improves but stays low (from eight to seventeen per cent, which the authors flag as a weakness). Their design is single-snapshot: the notes of an encounter are pooled to diagnose a condition that has already occurred, it needs credentialed note data (MIMIC-IV), and it needs an LLM in the pipeline. Concept bottleneck frameworks have also been applied to generic time-series forecasting benchmarks, but not, as far as we can tell, to clinical early warning or to this dataset.

\textbf{Where this work sits.} Compared with Narain et al.~\cite{narain2025}, this study keeps the concept bottleneck idea but makes it temporal (concept estimates updated hour-by-hour, so the model is a real early-warning system and concepts can be intervened on at any hour), moves from retrospective ARDS diagnosis on credentialed notes to early sepsis prediction on the openly licensed PhysioNet 2019 dataset, and replaces the LLM concept-generation step with closed-form clinical formulas that also act as free self-supervision for a learned temporal concept encoder. Compared with the post-hoc sepsis-interpretability literature, the model here is interpretable by construction and supports faithful concept-level intervention, at a measured cost in raw predictive performance which we report in full.

\section{Materials and Methods}

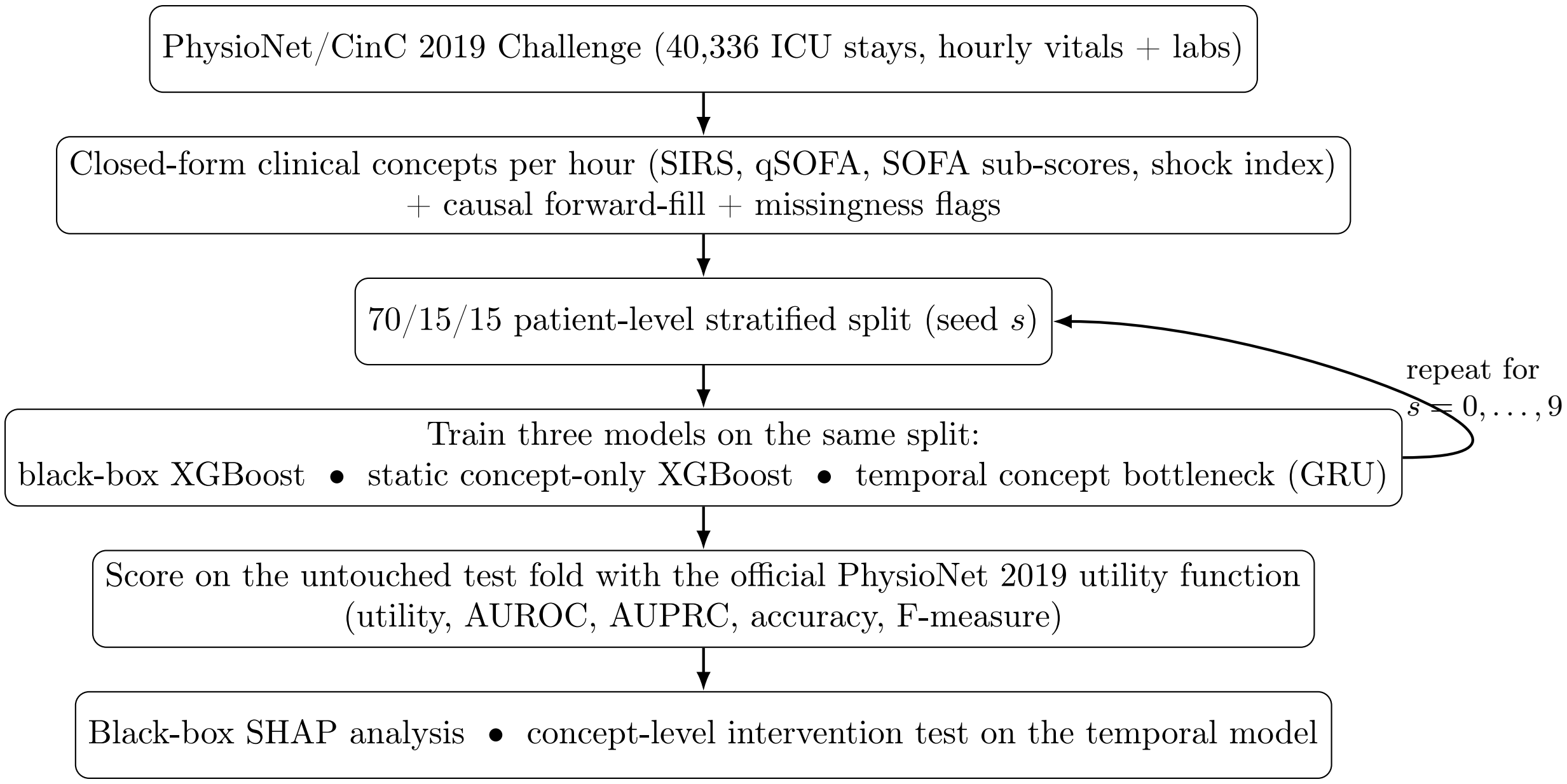
\begin{figure}[h]
\centering
\begin{tikzpicture}[
  box/.style={draw, rounded corners, align=center, minimum height=0.9cm, minimum width=7.2cm, font=\small},
  arr/.style={-{Latex[length=2mm]}, thick}
]
\node[box] (data) {PhysioNet/CinC 2019 Challenge (40{,}336 ICU stays, hourly vitals + labs)};
\node[box, below=0.45cm of data] (concepts) {Closed-form clinical concepts per hour (SIRS, qSOFA, SOFA sub-scores, shock index)\\ + causal forward-fill + missingness flags};
\node[box, below=0.45cm of concepts] (split) {70/15/15 patient-level stratified split (seed $s$)};
\node[box, below=0.45cm of split] (models) {Train three models on the same split:\\ black-box XGBoost \ $\bullet$ \ static concept-only XGBoost \ $\bullet$ \ temporal concept bottleneck (GRU)};
\node[box, below=0.45cm of models] (eval) {Score on the untouched test fold with the official PhysioNet 2019 utility function\\ (utility, AUROC, AUPRC, accuracy, F-measure)};
\node[box, below=0.45cm of eval] (xai) {Black-box SHAP analysis \ $\bullet$ \ concept-level intervention test on the temporal model};

\draw[arr] (data) -- (concepts);
\draw[arr] (concepts) -- (split);
\draw[arr] (split) -- (models);
\draw[arr] (models) -- (eval);
\draw[arr] (eval) -- (xai);
\draw[arr] (models.east) to[out=0, in=0, looseness=1.5] node[midway, right, font=\footnotesize, align=left] {repeat for\\$s = 0,\dots,9$} (split.east);
\end{tikzpicture}
\caption{Overview of the study pipeline. Concept computation, the patient-level split, and the training and scoring of all three models are repeated independently for 10 random seeds; the SHAP analysis and the concept-intervention test are then run on the trained models.}
\label{fig:pipeline}
\end{figure}

Figure~\ref{fig:pipeline} gives an overview of the pipeline described in this section, from the raw Challenge files to the three trained models and the two evaluations (multi-seed scoring and concept intervention), and shows which stages are repeated for every one of the 10 seeds.

\subsection{Dataset}

We use the public training split of the PhysioNet/CinC 2019 Challenge dataset~\cite{reyna2020}, which is openly licensed and needs no credentialing, unlike MIMIC-IV. It contains 40,336 ICU stays (20,336 from hospital system A and 20,000 from system B), released as one pipe-separated file per stay with one row per hour. Each row has 8 vital signs, 26 laboratory values, 6 demographic or administrative fields (including age, sex, hours since ICU admission and hours between hospital and ICU admission) and the binary Sepsis-3 label. After building the hourly table the dataset has 1,552,210 patient-hours, of which 2,932 stays (7.3\%) are sepsis-positive at some hour, which matches the prevalence reported for this benchmark in the literature and is a basic check that the label handling did not silently corrupt anything.

The label is defined by Sepsis-3~\cite{singer2016} and is back-dated to start 6 hours before the clinical suspicion of sepsis, which is what makes the task an early-warning task and not a diagnosis task. One field which clinical scoring systems normally use is not present in this dataset: there is no Glasgow Coma Scale or mental-status field, so the neurological component of qSOFA and of SOFA cannot be computed. This is a documented property of the dataset, not a limitation of our method, and it means our qSOFA and SOFA concepts are partial (built from the components that are available).

\subsection{Clinical Concept Vocabulary}

The concept vocabulary is made of standard, published clinical scoring systems for the sepsis spectrum, each computed with its closed-form formula directly from the numeric fields:

\begin{itemize}
    \item \textbf{SIRS}~\cite{bone1992}: the temperature, heart-rate, respiratory (respiratory rate or $\mathrm{PaCO_2}$) and white-blood-cell criteria, plus their sum (\texttt{sirs\_total}).
    \item \textbf{qSOFA}~\cite{seymour2016}: the respiratory-rate and systolic-blood-pressure criteria, plus their partial sum (the GCS component is unavailable, see above).
    \item \textbf{SOFA}~\cite{vincent1996}: the respiratory, coagulation, hepatic, cardiovascular and renal sub-scores, plus their partial sum. The respiratory sub-score uses the $\mathrm{SpO_2}/\mathrm{FiO_2}$ ratio as a substitute for $\mathrm{PaO_2}/\mathrm{FiO_2}$, which is a standard substitution when arterial $\mathrm{PaO_2}$ is not measured~\cite{rice2007} ($\mathrm{PaO_2}$ is not a field in this dataset). The cardiovascular sub-score is MAP-only, because vasopressor-dose fields are not available.
    \item \textbf{Shock index}: heart rate divided by systolic blood pressure, an established simple bedside early-warning ratio.
\end{itemize}

This gives a base vocabulary of 15 concepts. A 16th concept, \texttt{lactate\_elevated} (lactate $> 2$ mmol/L, the standard clinical threshold and part of the Sepsis-3 septic-shock definition), was added later after the SHAP analysis of the black box (Section~\ref{sec:shap-methods}) showed that lactate was one of the black box's most important features with no equivalent in the 15-concept set. The effect of adding it is examined in the ablation (Section~\ref{sec:ablation-methods}) rather than assumed to be helpful.

Every concept is computed for every hour where the underlying measurements exist, and is left missing otherwise. Concept observation is very uneven: the vitals-derived concepts are observed on most hours (roughly 84--93\% of hours), while the lab-derived concepts are observed rarely (for example about 2\% of hours for the respiratory SOFA sub-score, 6--7\% for the renal and coagulation sub-scores, 8\% for the SIRS white-cell criterion). This split matters for interpreting the results: the ``learn to estimate a concept through the gaps'' behaviour of the temporal encoder is doing real work mainly for the lab-derived concepts, and comparatively little for the vitals-derived ones which a naive forward-fill already handles well.

\subsection{Feature Preparation}

For all models, raw values are causally forward-filled within a patient (a value measured at hour $t$ is usable at every hour $t' \ge t$, never from the future), and a binary missingness flag is added for every vital and lab, which is the standard way this benchmark's literature handles the irregular and sparse sampling. The black-box model sees the forward-filled raw vitals, labs and demographics plus all the missingness flags. The static concept-only model sees only the forward-filled concept columns. The temporal model's encoder sees the forward-filled raw features, and in its best configuration also the missingness flags (this is one axis of the ablation).

\subsection{Models}

\textbf{Black-box baseline.} An XGBoost~\cite{chen2016} classifier (300 trees, max depth 5, learning rate 0.05, subsample and column-subsample 0.8, \texttt{scale\_pos\_weight} set to the training negative/positive ratio) on the full forward-filled raw feature set plus missingness flags, explained post-hoc with SHAP. This is ``the way this benchmark is normally done'' and is the upper reference point.

\textbf{Static concept-only baseline.} The same XGBoost configuration, but restricted to only the closed-form concept columns, naively forward-filled, with no learned imputation and no temporal structure. This is the closest port of Narain et al.'s single-snapshot design~\cite{narain2025} to this dataset, and it is the ablation that isolates what the temporal, learned-imputation encoder adds.

\textbf{Temporal concept bottleneck model (the contribution).} A causal GRU (hidden size 64) reads the per-hour feature vector and, through a linear head, produces an estimate $\hat{c}_t$ of the whole concept vector at every hour $t$. A small task head (one hidden layer of size 16, ReLU) then maps $\hat{c}_t$ --- and nothing else --- to the sepsis logit at hour $t$. Because the task head sees only the concept estimates, the model is a genuine bottleneck: every prediction is a function of the named concepts alone, and a concept can be edited at a chosen hour and the task head re-run to get a faithful counterfactual. Training is joint, following the standard concept-bottleneck regime~\cite{koh2020}: the total loss is a masked mean-squared error on the concept estimates (computed only on the hours where the closed-form concept value exists, so the encoder is supervised by the formulas themselves) plus a masked, positive-weighted binary cross-entropy on the task. The positive weight mirrors the black box's \texttt{scale\_pos\_weight} and is needed because the hour-level positive rate is far below the 7.3\% patient-level prevalence; without it the model minimises loss by predicting near-zero everywhere, which scores exactly zero on the official utility metric. The model trains for 20 epochs with Adam (learning rate $10^{-3}$, batch size 64).

\subsection{Multi-Seed Evaluation Protocol}
\label{sec:multiseed}

For each of 10 random seeds (0 to 9) we draw a 70/15/15 patient-level split, stratified by whether the patient ever becomes septic, and we never split a patient's hours across sets (that would leak future timesteps of the same stay). All three models are trained on the same 70\% training partition of that seed and scored on the same untouched 15\% test partition, so the comparison is paired at the seed level. We report the mean and the standard deviation of every metric across the 10 seeds rather than a single number.

\subsection{Evaluation Metrics}

The primary metric is the official PhysioNet/CinC 2019 utility score~\cite{reyna2020}, computed with the reference implementation released by the Challenge organisers (used verbatim, not reimplemented). It rewards a positive prediction in the window from 12 hours before to 3 hours after sepsis onset, gives a small penalty for a false alarm, and a large penalty for a late or missed detection; an ``always predict negative'' strategy scores 0 by construction. We also report AUROC, AUPRC, accuracy and F-measure from the same reference scorer.

\subsection{Statistical Significance Testing}
\label{sec:sigtest-methods}

Significance testing was built into this project from the start rather than added after a headline number existed. For any ``model A beats model B'' claim, we take the 10 paired per-seed differences $d_s = \mathrm{metric}_A^{(s)} - \mathrm{metric}_B^{(s)}$, form a 95\% confidence interval for the mean difference by bootstrap resampling of the 10 differences (10{,}000 resamples), and cross-check with a Wilcoxon signed-rank test on the differences. A difference is called significant only if the bootstrap CI excludes zero; the Wilcoxon $p$-value is reported alongside as a non-parametric check that does not assume the per-seed differences are normal. With only 10 seeds the smallest Wilcoxon $p$-value attainable is $2/2^{10} = 0.002$.

\subsection{Ablation}
\label{sec:ablation-methods}

To understand where the temporal model's advantage comes from, we run all four combinations of \{15, 16 concepts\} $\times$ \{without, with missingness-flag encoder inputs\}, on the same 10 seeds, in one internally consistent run (40 training runs total). This separates the effect of the concept-set size from the effect of the encoder inputs, instead of leaving them tangled together, and it is what identifies the configuration reported as the model's best.

\subsection{Concept-Intervention Evaluation}
\label{sec:intervention-methods}

The interpretability payoff of a bottleneck, which a post-hoc explanation cannot give, is that a concept can be edited and the downstream effect read off faithfully. We test this systematically on the best configuration. We take 150 real septic test patients, and for each one at its peak-risk hour we override each concept in turn to a ``clinically worse'' value and, separately, to a ``clinically normal'' value, re-run the task head, and record whether the predicted probability moved in the clinically expected direction (up for the worse override, down for the normal override). For every concept this gives 150 trials per direction, which we test against a 50\% chance rate with a binomial test. A concept whose interventions move the probability the right way significantly more often than chance is behaving in a causally sensible way; a concept that is significantly \emph{backwards} is a real problem and is reported as such.

\subsection{Black-Box SHAP Analysis}
\label{sec:shap-methods}

To see what the black box relies on that the concept set might be missing, we retrain the seed-0 black box and run \texttt{shap.TreeExplainer}~\cite{lundberg2017} on a 5{,}000-row test sample, ranking features by mean absolute SHAP value. This is used in two ways: as a description of the black box, and as the concrete, non-post-hoc justification for adding the \texttt{lactate\_elevated} concept (whose actual usefulness is then tested in the ablation, not assumed).

\section{Results}

\subsection{Three-Model Comparison}

\begin{figure}[h]
\centering
\includegraphics[width=0.85\linewidth]{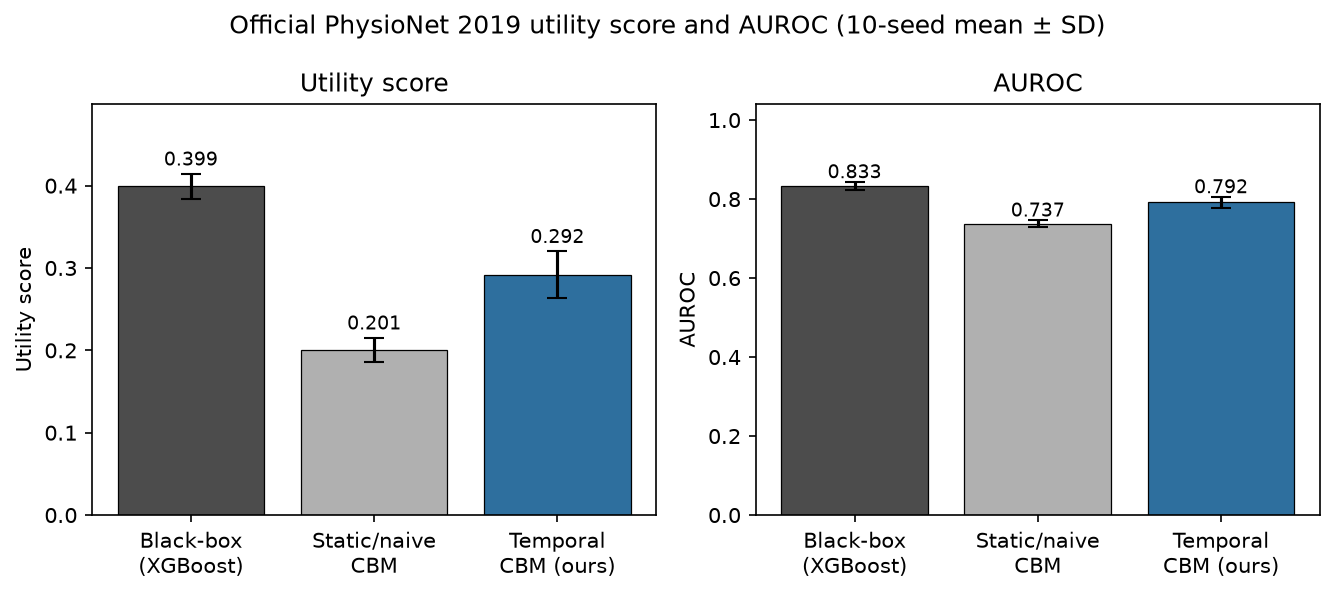}
\caption{Official PhysioNet 2019 utility score (left) and AUROC (right) for the three models, 10-seed mean with error bars showing one standard deviation.}
\label{fig:comparison}
\end{figure}

Table~\ref{tab:main} reports the 10-seed mean and standard deviation of every metric for the three models, and Figure~\ref{fig:comparison} shows the utility score and AUROC. The static concept-only baseline is far behind the black box on every metric (utility 0.201 vs.\ 0.399), which is the standard, well-documented concept-bottleneck trade-off: a small hand-built concept vocabulary necessarily discards information a black box can still use. The temporal concept bottleneck model sits between the two, at a mean utility of 0.292 and a mean AUROC of 0.792.

\begin{table}[h]
\centering
\caption{Ten-seed results for the three models on the PhysioNet/CinC 2019 test folds (mean $\pm$ standard deviation). The utility score is the official Challenge primary metric.}
\label{tab:main}
\resizebox{\textwidth}{!}{%
\begin{tabular}{lccccc}
\toprule
Model & Utility & AUROC & AUPRC & Accuracy & F-measure \\
\midrule
Black-box (XGBoost)              & 0.399 $\pm$ 0.015 & 0.833 $\pm$ 0.010 & 0.106 $\pm$ 0.010 & 0.834 $\pm$ 0.004 & 0.124 $\pm$ 0.003 \\
Static/naive CBM (16 concepts)   & 0.201 $\pm$ 0.015 & 0.737 $\pm$ 0.008 & 0.054 $\pm$ 0.005 & 0.721 $\pm$ 0.006 & 0.076 $\pm$ 0.002 \\
\textbf{Temporal CBM (ours)}     & \textbf{0.292 $\pm$ 0.028} & \textbf{0.792 $\pm$ 0.013} & \textbf{0.083 $\pm$ 0.007} & \textbf{0.753 $\pm$ 0.055} & \textbf{0.091 $\pm$ 0.010} \\
\bottomrule
\end{tabular}%
}
\end{table}

\subsection{Temporal CBM vs.\ the Static Concept-Only Baseline}

\begin{figure}[h]
\centering
\includegraphics[width=0.62\linewidth]{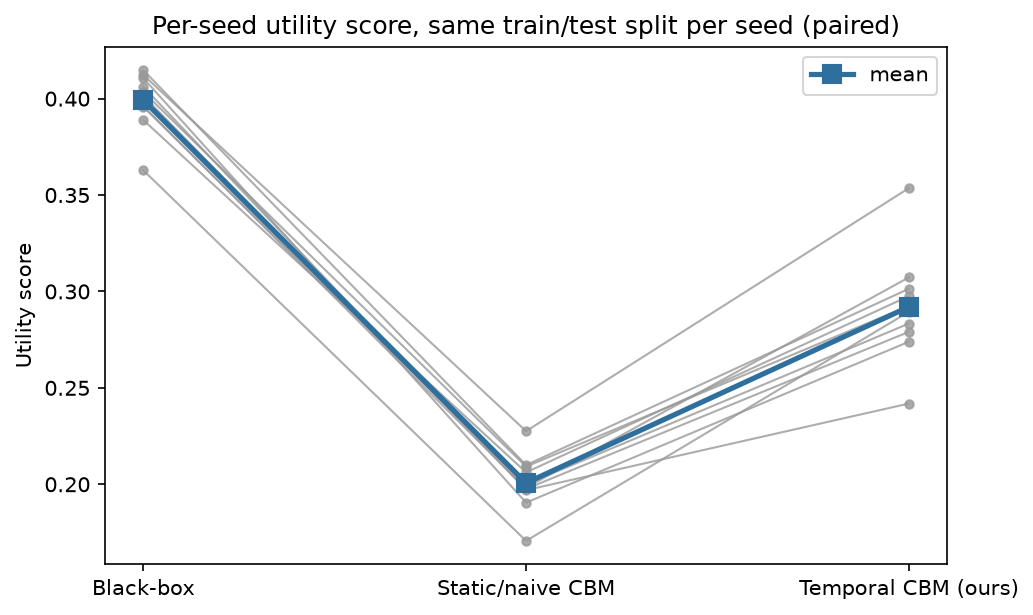}
\caption{Per-seed utility score for the three models, with the same train/test split used for all three models on each seed (grey lines are the 10 seeds, blue is the mean). The temporal CBM is above the static CBM on every seed.}
\label{fig:perseed}
\end{figure}

This is the comparison that tests whether the temporal, self-supervised encoder is worth its added complexity. Table~\ref{tab:sig-static} reports the paired 10-seed test. The temporal model is significantly better on the primary utility score ($+0.091$, 95\% CI $[+0.078, +0.105]$, Wilcoxon $p = 0.002$) and on AUROC, AUPRC and F-measure. The one metric where the improvement is not robust is plain accuracy: the mean difference is positive ($+0.033$) but the bootstrap CI sits essentially against zero and the Wilcoxon $p$-value is 0.06, so we do not count accuracy as a metric on which the temporal model reliably beats the static one. Figure~\ref{fig:perseed} shows the per-seed utility scores as paired lines, and the temporal model is above the static model on all 10 seeds.

\begin{table}[h]
\centering
\caption{Temporal CBM vs.\ the static/naive concept-only baseline, paired over 10 seeds. A difference is significant only if the 95\% bootstrap CI excludes zero.}
\label{tab:sig-static}
\begin{tabular}{lccc}
\toprule
Metric & Mean difference (temporal $-$ static) & 95\% bootstrap CI & Wilcoxon $p$ \\
\midrule
Utility     & $+0.091$ & $[+0.078,\ +0.105]$ & 0.002 \\
AUROC       & $+0.054$ & $[+0.050,\ +0.059]$ & 0.002 \\
AUPRC       & $+0.028$ & $[+0.024,\ +0.033]$ & 0.002 \\
F-measure   & $+0.016$ & $[+0.010,\ +0.022]$ & 0.002 \\
Accuracy    & $+0.033$ & $[+0.001,\ +0.063]$ & 0.065 \ (not robust) \\
\bottomrule
\end{tabular}
\end{table}

On the primary metric, the temporal model closes a little under half of the gap between the static concept-only model (0.201) and the black box (0.399): $(0.292 - 0.201) / (0.399 - 0.201) \approx 46\%$.

\subsection{Temporal CBM vs.\ the Black Box}

The temporal model is significantly worse than the black box on every metric (utility $-0.107$, 95\% CI $[-0.126, -0.090]$; AUROC $-0.041$, 95\% CI $[-0.045, -0.038]$; AUPRC, accuracy and F-measure all significantly worse, Wilcoxon $p = 0.002$ throughout). This is expected and is not something we try to explain away: it is the price of forcing every prediction through 15 named concepts. The honest headline is that the temporal model recovers real, measurable value relative to a naive concept-only model while staying interpretable by design, not that it matches the black box.

\subsection{Ablation}

\begin{figure}[h]
\centering
\includegraphics[width=0.62\linewidth]{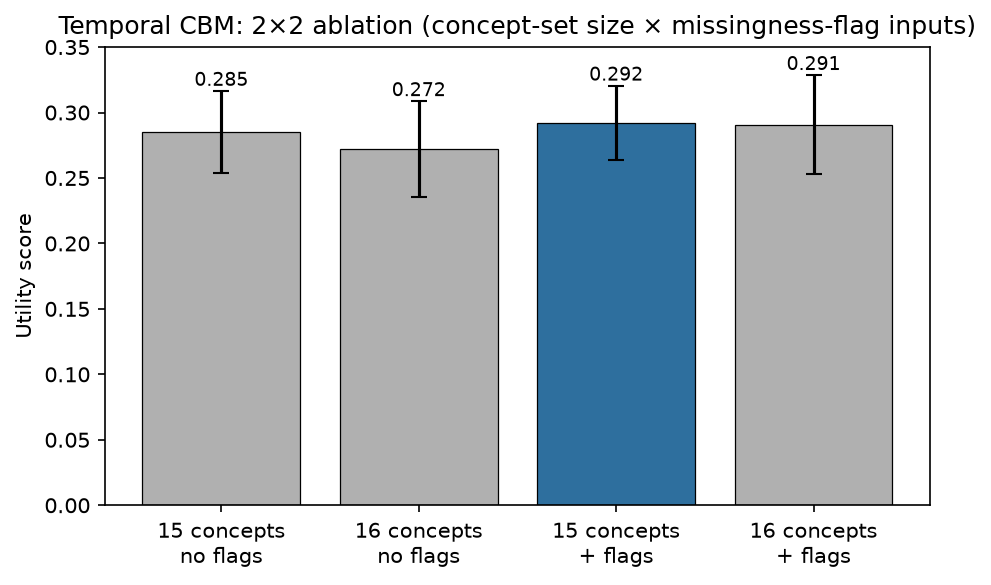}
\caption{Temporal CBM $2\times2$ ablation on the utility score (10-seed mean, error bars one standard deviation). The best configuration (15 concepts $+$ flags) is highlighted.}
\label{fig:ablation}
\end{figure}

Table~\ref{tab:ablation} and Figure~\ref{fig:ablation} decompose the temporal model over the concept-set size and the encoder inputs. Two things come out of it. First, missingness-flag inputs help: the effect is $+0.019$ utility at 16 concepts (95\% CI $[+0.011, +0.028]$, significant) and $+0.007$ at 15 concepts (CI includes zero). Second, and less obvious, the extra \texttt{lactate\_elevated} concept does \emph{not} help the temporal model and in one condition significantly hurts it: adding it costs $-0.013$ utility without flags (95\% CI $[-0.024, -0.005]$, significant) and is a wash with flags. This is the opposite of what the same concept does for the static baseline, where adding lactate gave a real, measurable boost. The best configuration by mean utility is therefore \textbf{15 concepts with missingness-flag inputs} (0.292), and this is the configuration used everywhere else in the paper.

\begin{table}[h]
\centering
\caption{$2\times2$ ablation of the temporal CBM on the utility score (10-seed mean). ``$+$ flags'' means the encoder also sees the missingness indicators.}
\label{tab:ablation}
\begin{tabular}{lcc}
\toprule
 & 15 concepts & 16 concepts (with \texttt{lactate\_elevated}) \\
\midrule
No missingness flags   & 0.285 & 0.272 \\
$+$ missingness flags   & \textbf{0.292} & 0.291 \\
\bottomrule
\end{tabular}
\end{table}

Why a canonical sepsis marker can hurt this model is examined together with the intervention results below.

\subsection{Black-Box SHAP Analysis}

\begin{figure}[h]
\centering
\includegraphics[width=0.62\linewidth]{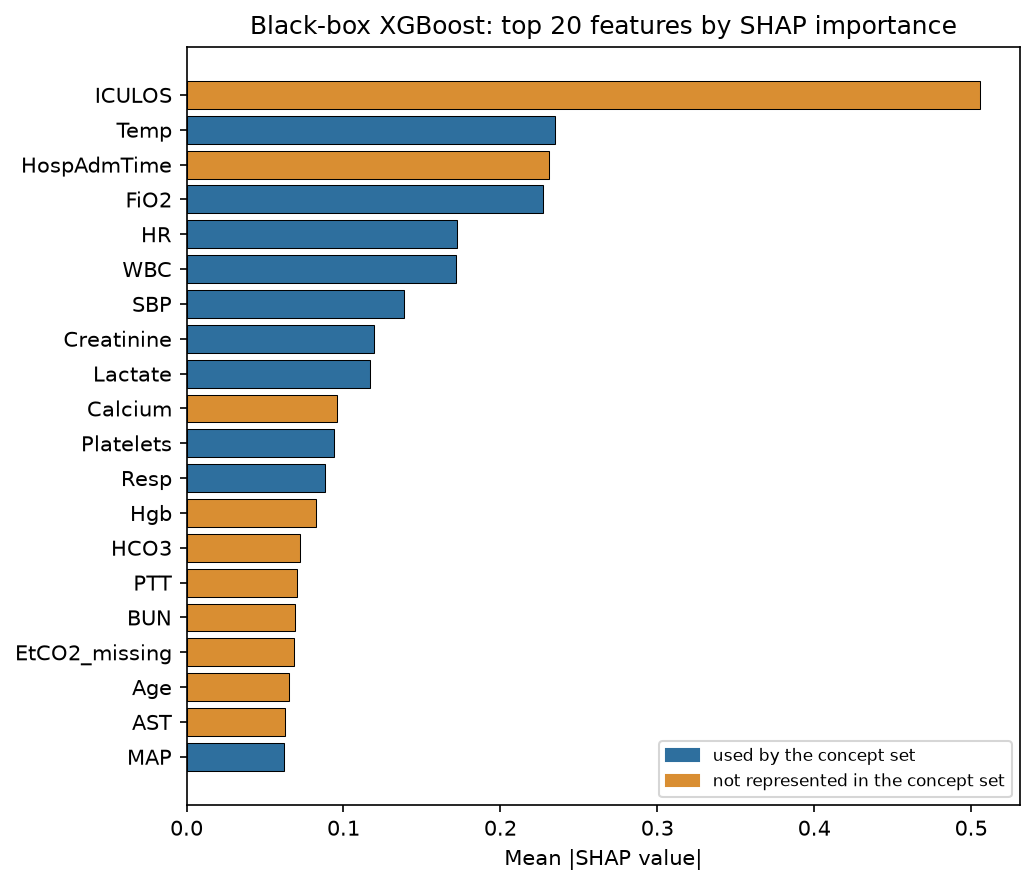}
\caption{Black-box XGBoost, top 20 features by mean absolute SHAP value (seed-0 model, 5{,}000-row test sample). Bars are coloured by whether the feature is used by the closed-form concept set.}
\label{fig:shap}
\end{figure}

Figure~\ref{fig:shap} shows the black box's top 20 features by SHAP importance. The single most important feature is \texttt{ICULOS} (hours since ICU admission, essentially a time index), followed by temperature, hours-to-ICU-admission, $\mathrm{FiO_2}$, heart rate and white-cell count. Of the top 20, 11 are not represented in the 15-concept vocabulary; most of these are redundant labs, an administrative time field, or a missingness indicator, but one, lactate, is an independently recognised sepsis and septic-shock severity marker. This is why \texttt{lactate\_elevated} was added and tested as a 16th concept; the ablation above then showed that, for this architecture, it does not help.

\subsection{Concept-Intervention Results}

\begin{figure}[h]
\centering
\includegraphics[width=0.7\linewidth]{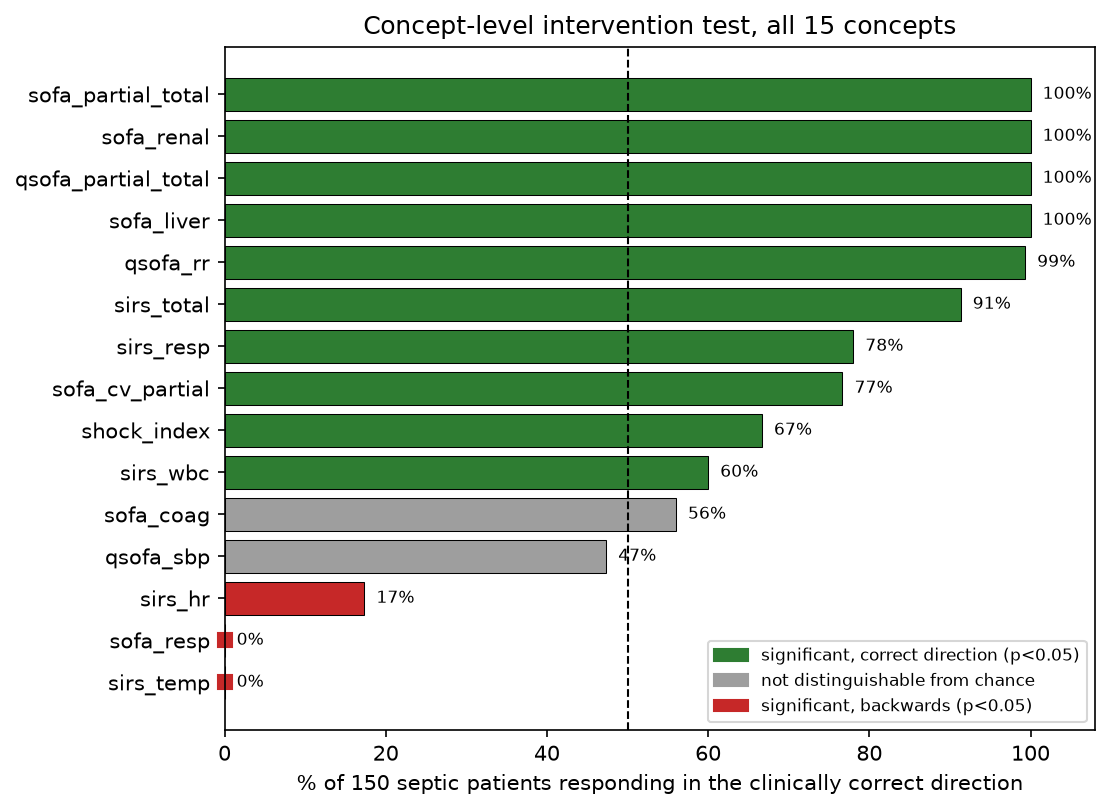}
\caption{Concept-level intervention test, all 15 concepts. Green: the intervention moves the prediction in the clinically correct direction significantly more often than chance ($p < 0.05$). Grey: not distinguishable from chance. Red: significantly backwards. The dashed line is the 50\% chance rate.}
\label{fig:intervention}
\end{figure}

Table~\ref{tab:intervention} and Figure~\ref{fig:intervention} report the systematic intervention test on the 150 septic patients. For the ``clinically worse'' override direction:

\begin{itemize}
    \item \textbf{10 of the 15 concepts move the prediction in the clinically correct direction significantly more often than chance} ($p < 0.05$, most $p < 0.0001$). The renal, hepatic and partial-SOFA and partial-qSOFA sub-scores, and the qSOFA respiratory-rate criterion, are correct on 99--100\% of the 150 patients; \texttt{sirs\_total} is correct on 91\%, and \texttt{sirs\_resp}, \texttt{sofa\_cv\_partial}, \texttt{shock\_index} and \texttt{sirs\_wbc} are also significant. This is the concept-bottleneck interpretability payoff on a solid statistical footing rather than a hand-picked anecdote: for these concepts, editing the concept produces a sensible counterfactual, which a black box's SHAP ranking cannot demonstrate.
    \item \textbf{2 of the 15 are not distinguishable from chance:} the coagulation SOFA sub-score (56\%, $p = 0.16$) and the qSOFA systolic-blood-pressure criterion (47\%, $p = 0.57$ in this direction). These concepts are effectively uninformative for this model, not actively harmful.
    \item \textbf{3 of the 15 are significantly backwards} ($p < 0.05$, two-sided): the SIRS heart-rate criterion (correct on only 17\% of patients), the SIRS temperature criterion (0\%), and the respiratory SOFA sub-score (0\%, and the largest-magnitude effect of any concept, about $-0.30$ mean probability shift).
\end{itemize}

\begin{table}[h]
\centering
\caption{Concept-level intervention test on 150 septic patients, ``clinically worse'' override direction. ``\% correct'' is the fraction of patients whose predicted probability moved in the clinically expected direction; the $p$-value is a binomial test against 50\% chance.}
\label{tab:intervention}
\begin{tabular}{lccl}
\toprule
Concept & \% correct (n\,=\,150) & Binomial $p$ & Verdict \\
\midrule
\texttt{sofa\_renal}            & 100.0 & $<10^{-4}$ & significant, correct direction \\
\texttt{sofa\_liver}            & 100.0 & $<10^{-4}$ & significant, correct direction \\
\texttt{sofa\_partial\_total}   & 100.0 & $<10^{-4}$ & significant, correct direction \\
\texttt{qsofa\_partial\_total}  & 100.0 & $<10^{-4}$ & significant, correct direction \\
\texttt{qsofa\_rr}              & 99.3  & $<10^{-4}$ & significant, correct direction \\
\texttt{sirs\_total}            & 91.3  & $<10^{-4}$ & significant, correct direction \\
\texttt{sirs\_resp}             & 78.0  & $<10^{-4}$ & significant, correct direction \\
\texttt{sofa\_cv\_partial}      & 76.7  & $<10^{-4}$ & significant, correct direction \\
\texttt{shock\_index}           & 66.7  & $5\times10^{-5}$ & significant, correct direction \\
\texttt{sirs\_wbc}              & 60.0  & 0.018 & significant, correct direction \\
\texttt{sofa\_coag}             & 56.0  & 0.16  & not distinguishable from chance \\
\texttt{qsofa\_sbp}             & 47.3  & 0.57  & not distinguishable from chance \\
\texttt{sirs\_hr}               & 17.3  & $<10^{-4}$ & \textbf{significant, backwards} \\
\texttt{sirs\_temp}             & 0.0   & $<10^{-4}$ & \textbf{significant, backwards} \\
\texttt{sofa\_resp}             & 0.0   & $<10^{-4}$ & \textbf{significant, backwards} \\
\bottomrule
\end{tabular}
\end{table}

We checked all four problem concepts (the 3 backwards ones and \texttt{lactate\_elevated}) against the raw data, and they are not the same kind of finding.

\textbf{\texttt{lactate\_elevated}: the model faithfully learned a confounded pattern.} Among the 2.7\% of hours where lactate was actually measured, the same-hour sepsis-label rate is if anything slightly \emph{lower} when lactate is elevated (about 4.4\%) than when it is normal (about 5.0\%), and the same holds when restricted to patients who eventually become septic. So the raw data itself does not show the clinically expected direction at the hour level. The most likely reason is a timing artefact of the benchmark: the label is deliberately back-dated to before clinical recognition, but lactate is usually ordered \emph{after} a clinician already suspects sepsis, so at the exact hours the label calls ``early sepsis'' the confirmatory labs have often not been drawn yet. This is a real, verifiable property of the benchmark that the intervention method surfaced, and it explains why forcing a jointly-trained bottleneck to route information through a concept with confounded supervision can add noise that an independently-trained static model (which can simply down-weight a noisy feature) does not suffer.

\textbf{The 3 backwards concepts: a genuine, unresolved model limitation.} For \texttt{sirs\_temp}, \texttt{sirs\_hr} and \texttt{sofa\_resp}, the raw univariate data \emph{does} show the clinically correct direction (elevated temperature: 3.8\% vs.\ 1.5\% same-hour sepsis rate; elevated heart rate: 2.6\% vs.\ 1.4\%; severe respiratory sub-score: 4.6\% vs.\ 3.2\%), and \texttt{sirs\_hr} has about 90\% data coverage, so this is not a sparse-supervision problem. The model's intervention behaviour contradicts even the simple correct direction for three well-observed concepts. We do not have a verified explanation for this; the most plausible direction is something about the joint-training dynamics or multivariate interactions with correlated raw features, but that has not been diagnosed. We report it as an open limitation. It does not invalidate the 10 concepts that are significant and correct --- if anything, reporting all 15 including the 3 that fail is what makes the 10 credible.

\section{Discussion}
\label{sec:discussion}

\textbf{What the result shows.} On this early-warning benchmark, a temporal, self-supervised concept bottleneck recovers a real and statistically significant part of the accuracy gap between a naive concept-only model and a black box (a little under half of the gap on the primary utility metric, $+0.091$ utility over the static baseline, tight CI, significant on 10 out of 10 seeds), while keeping the property that the prediction is a function of 15 named clinical concepts and that any concept can be edited at any hour with a faithful downstream effect. For the 10 concepts that pass the intervention test, this gives the clinician something a post-hoc explanation of a black box does not: not just ``this concept mattered,'' but ``if this concept were normal, the alert would go down, and here is by how much.''

\textbf{The ablation lesson.} The advantage over the naive baseline needs missingness-aware encoder inputs, not a bigger concept vocabulary. Adding a canonical, clinically motivated concept (lactate) that measurably helps a simple model can measurably hurt a jointly-trained bottleneck when that concept's own supervision is confounded in the data. This is a concrete, transferable point about concept-set design that only came out of running the full ablation and taking the intervention anomaly seriously.

\textbf{Limitations, stated plainly.} \emph{First}, the model does not beat the black box on any metric, and it is significantly behind on all of them; the contribution is recovering interpretable value, not state-of-the-art accuracy. \emph{Second}, 3 of the 15 concepts show significantly backwards intervention behaviour that contradicts even the raw-data direction, and we do not have a verified explanation for it --- this is a real open problem, not a rounding issue. \emph{Third}, the concept vocabulary is partial by necessity: this dataset has no GCS or mental-status field, so the neurological components of qSOFA and SOFA are missing, and the cardiovascular SOFA sub-score is MAP-only because vasopressor-dose fields are absent. \emph{Fourth}, the ``learn to impute a concept through missingness'' mechanism is doing real work only for the roughly five lab-derived concepts; for the vitals-derived concepts, which are observed most hours, a naive forward-fill is already close, so the temporal advantage is concentrated in a subset of the vocabulary. \emph{Fifth}, all significance testing is over 10 seeds on a single dataset; the intervals should be read as evidence against the improvement being seed noise, not as a precise effect size, and the result has not been reproduced on a second sepsis dataset. \emph{Sixth}, the temporal model was trained and evaluated entirely on cloud GPUs synced by hand from a machine that cannot run the framework locally, a workflow which caused real bugs during development (including one earlier temporal-model result that was retracted after the ablation revealed a silent file-sync failure); the numbers reported here are from a single clean, checkpointed run, but the workflow is a source of risk worth stating. \emph{Finally}, the utility metric and the label definition are specific to this benchmark, and the strong intervention results for the SOFA sub-scores are partly a consequence of those sub-scores being close to the diagnostic criteria the label is built from, so this behaviour should not be assumed to transfer unchanged to a different sepsis definition or a different care setting.

\textbf{We want to be clear} that the contribution here is an interpretable-by-design architecture and a rigorous evaluation of it, not a new state-of-the-art on the PhysioNet 2019 utility score. The temporal concept bottleneck loses to the black box, as an interpretable-by-design model is expected to. What it provides that the black box does not is a prediction that is a transparent function of named clinical concepts, together with a statistically tested account of which of those concepts it uses sensibly and which it does not.

\section{Conclusion}

We presented a temporal concept bottleneck model for sepsis early warning which updates an estimate of each of 15 closed-form clinical concepts hour-by-hour and predicts sepsis from the concept vector alone, with no manual concept labelling and no large language model anywhere in the pipeline. On the full PhysioNet/CinC 2019 Challenge dataset, scored with the official utility metric over 10 seeds with paired significance testing, the model reaches a mean utility of 0.292, against 0.201 for a static concept-only baseline and 0.399 for a black-box XGBoost model. The improvement over the static baseline is $+0.091$ utility (95\% CI $[+0.078, +0.105]$, Wilcoxon $p = 0.002$), it holds on every one of the 10 seeds, and it survives a full $2\times2$ ablation which also shows that the advantage comes from missingness-aware inputs and not from a larger concept vocabulary. A systematic intervention test on 150 septic patients finds 10 of the 15 concepts causally sensible, 2 uninformative and 3 significantly backwards; the last of these is reported as an open limitation rather than removed. The model stays significantly behind the black box on every metric, which is the expected cost of the bottleneck. Future work should reproduce the result on a second sepsis dataset, diagnose the backwards-concept behaviour, and test whether letting the encoder also learn a small number of free (unnamed) concepts alongside the closed-form ones narrows the remaining gap to the black box without giving up the audit and intervention properties.

\section*{Data Availability Statement}

The dataset used in this study, the PhysioNet/Computing in Cardiology 2019 Challenge dataset~\cite{reyna2020}, is publicly available from PhysioNet (\url{https://physionet.org/content/challenge-2019/1.0.0/}) under an open licence and requires no credentialing. The official scoring code is available from the Challenge organisers (\url{https://github.com/physionetchallenges/evaluation-2019}).

\section*{Code Availability}

The pipeline (concept engineering, the two XGBoost baselines, the temporal concept bottleneck model, the multi-seed and ablation harness, the concept-intervention evaluation, the SHAP analysis, the significance tests and figure generation) was implemented in Python using scikit-learn, XGBoost, PyTorch, SHAP and the official PhysioNet 2019 scoring code. The analysis code is available from the author upon reasonable request.

\section*{Ethics Statement}

This study uses only a publicly available, de-identified dataset released for an open research challenge and did not involve the collection of new data from human participants. No ethical approval was required for this analysis. This is a methodological study; the model is not a medical device and is not intended for clinical use in its current form.

\section*{Funding}

This research did not receive any specific grant from funding agencies in the public, commercial, or not-for-profit sectors.

\section*{Competing Interests}

The author declares no competing interests.

\section*{Author Contributions}

Hassan Farooq is the sole author and is responsible for all aspects of this work: conceptualization, methodology, software, formal analysis, investigation, visualization, and writing.

\end{document}